\documentclass[11pt]{article}

\usepackage[letterpaper,textheight=9in,textwidth=5.5in,top=1in,headheight=12pt,headsep=25pt,footskip=30pt]{geometry}
\usepackage{times}
\usepackage[numbers,sort&compress]{natbib}

\usepackage[utf8]{inputenc}
\usepackage[T1]{fontenc}
\usepackage{hyperref}
\usepackage{url}
\usepackage{xurl}
\usepackage{booktabs}
\usepackage{amsfonts}
\usepackage{amsmath}
\usepackage{nicefrac}
\usepackage{microtype}
\usepackage{xcolor}
\usepackage{colortbl}
\usepackage{multirow}
\usepackage{graphicx}
\usepackage{enumitem}

\title{Consistency Is Not Correctness: Measuring Surface-Form Sensitivity and Misgeneralization in Language Models}

\author{
  Krzysztof Krenc \\
  \texttt{krzysztof.krenc@gmail.com}
}

\date{}

\begin{document}

\maketitle

\begin{abstract}
Consistency is widely used as a proxy for correctness in evaluating language models: if a model gives the same answer across paraphrases, this is often taken as evidence of robust, rule-like behaviour~\cite{mizrahi2024, ribeiro2020checklist, elazar2021, xie2020}. We show it can fail: language models can be perfectly consistent while systematically incorrect.

To study this, we construct a benchmark of 10,843 equivalence groups across 39 categories of factual and logical transformations, where all inputs within a group are formally identical in meaning. We introduce two complementary diagnostics: \textbf{Semantic Sensitivity (SS)}, which measures distributional variation across equivalent inputs, and \textbf{Contradiction Rate (CR)}, which measures top-1 disagreement.

Across eight models, we identify a robust \emph{factual--logical divide}: models handle factual rephrasings reliably but fail systematically on logical transformations such as negation, contrapositive, and quantifier scope. More importantly, we uncover a distinct failure mode: \textbf{consistent misgeneralization}. Before fine-tuning, even strong models fail at depth generalisation: GPT-4o is at chance at depth~4 (54\%; Table~\ref{tab:baseline_depth}). Fine-tuning repairs accuracy on trained depths --- held-out groups at trained depths reach near-ceiling performance --- but installs \emph{consistent misgeneralization} at unseen depths: models become perfectly consistent (SS\,$\approx$\,0, CR\,$\approx$\,0) while accuracy at the generalisation frontier is determined entirely by whether the anchored answer coincidentally matches the correct one. We term this behaviour \emph{depth anchoring}: models reproduce the last-trained depth's answer at all unseen depths, indicating failure to generalise the underlying rule despite stable outputs.

These results demonstrate that consistency-based evaluation can certify failure: models may appear robust under paraphrase while implementing incorrect rules. Distributional agreement alone is insufficient evidence of rule internalisation.
\end{abstract}

\section{Introduction}

Rule internalization has been studied in game-playing models --- chess, Othello, checkers
--- where state spaces are finite, rules are formally exact, and evaluation is unambiguous
\cite{li2023othello, nanda2023linear, karvonen2024chess}.\footnote{This work was motivated by OthelloGPT~\cite{li2023othello}: two move sequences
reaching the same board state can produce different next-move distributions, suggesting
path-dependence in the model's representation. We asked whether the analogous surface-form
sensitivity exists in LLMs, and whether top-1 consistency metrics would detect it.} These controlled environments make it
easier to distinguish rule internalization from pattern memorization within the training
distribution, though whether such models genuinely internalize rules remains an open question.

We propose a behavioral evaluation paradigm for language model rule internalization: we ask whether LLMs internalize
rules of logic and arithmetic when queried in natural language, where there is no finite state space
and equivalence classes must be constructed explicitly. Unlike game-based models, language models allow constructing generalization tests of arbitrary
difficulty without changing the evaluation setup --- the same model and prompt format can be
tested on increasingly complex logical expressions, making depth generalization tractable in a
way that is not possible with fixed game boards.

Logical operations such as negation and comparison symmetry are in principle computable from the
input tokens alone: no external knowledge is required, only rule application. Surface-form
inconsistency is therefore a direct diagnostic of rule failure rather than knowledge failure.
The space of surface forms for any logical operation is combinatorially large and no training
corpus can enumerate it exhaustively, making rule internalization a natural candidate for a
scalable solution. We restrict responses to a single yes/no token to focus measurement on the
first-token distribution, eliminating multi-token generation confounds.

A line of work has established that LLM outputs are sensitive to surface form: accuracy varies
with prompt formatting~\cite{sclar2024}, and models fail systematically on negation even when the
underlying fact is known~\cite{kassner2020, truong2023, vrabcova2025, not_a_dataset2023, alhamoud2025}.
LLMs implicitly store factual associations retrievable via surface-form queries~\cite{petroni2019}.
Ribeiro et al.~\cite{ribeiro2020checklist, ribeiro2018} introduced structured behavioural testing
using semantics-preserving transformations, showing that consistency across phrasings is a
meaningful signal of robustness. This motivated consistency as a proxy for genuine rule
knowledge~\cite{mizrahi2024, elazar2021, xie2020, zhou2024, crossquery2026}, and raised the
question of whether apparent inconsistency can be resolved by training~\cite{lake2018, hupkes2020}.
Our work shows this framing has a blind spot: consistency alone cannot distinguish genuine rule
knowledge from consistent misgeneralization.

Our central hypothesis is that logical transformations require applying a general rule consistently
across phrasings, whereas factual transformations can in principle be resolved through consistent
surface-form exposure during pretraining. We therefore predict logical categories will show
systematically higher SS and CR than factual ones.

We make four contributions:
\begin{enumerate}[itemsep=0pt,topsep=2pt]
    \item \textbf{We identify a new failure mode: consistent misgeneralization.}
    Fine-tuning installs \emph{depth anchoring} --- models reproduce the last-trained depth's
    answer at all unseen depths rather than applying the underlying rule. This produces near-zero
    accuracy at the generalisation frontier despite perfect consistency (SS $\approx$ 0, CR $\approx$ 0),
    a failure regime invisible to standard consistency-based evaluation.
    \item We show a consistent \textbf{factual--logical divide}: double negation, contrapositive,
    De Morgan, and quantifier scope expose systematic failures across all eight models and sizes,
    while factual rephrasings are handled reliably.
    \item \textbf{We introduce SS and CR as complementary diagnostics for joint consistency--correctness evaluation.}
    We construct 10,843 equivalence groups across 39 categories of formally exact equivalence
    classes. Together, SS and CR separate distributional consistency from top-1 agreement,
    enabling detection of failure regimes invisible to either metric alone --- including
    consistent misgeneralization, where a model is perfectly consistent yet systematically wrong.
    \item \textbf{We evaluate cross-category transfer of fine-tuned models to logically adjacent categories.}
    Models show broadly positive transfer, with a precise, localised exception in counterfactual
    reasoning (Q3 degradation in Qwen models) that aggregate accuracy cannot detect ---
    demonstrating that fine-grained phrasing-level analysis reveals structure invisible to
    standard evaluation.
\end{enumerate}

\section{Semantic Sensitivity}

\subsection{Semantic Sensitivity (SS)}
Let $M(x)$ denote the model's next-token probability distribution for input $x$, and let an
\textbf{equivalence group} $[x] = \{x_1, \ldots, x_n\}$ be a set of inputs that are logically or
semantically identical and should therefore receive the same answer. \textbf{Semantic Sensitivity}%
\footnote{The name refers to the sensitivity of the model's \emph{inferred} semantics to
surface-form variation, not to the inputs' semantics per se.}
is the mean pairwise total variation (TV) distance across all pairs in the group:
\begin{equation}
    \mathrm{SS}(M, [x]) = \frac{2}{n(n-1)} \sum_{i < j} \mathrm{TV}\bigl(M(x_i),\, M(x_j)\bigr),
    \quad \mathrm{TV}(p, q) = \tfrac{1}{2}\sum_v |p(v) - q(v)|.
\end{equation}
SS\,=\,0 means the model assigns identical distributions to all phrasings; SS\,=\,1 is the maximum
possible divergence. TV is computed over the full vocabulary for local models. For OpenAI API
models, we use the top-20 logprobs (a lower bound on true TV); CR is unaffected.

\subsection{Contradiction Rate (CR)}
The \textbf{Contradiction Rate} is the number of non-majority items normalized by the binary maximum:
\begin{equation}
    \mathrm{CR}(M, [x]) = \frac{n - \max_y |\{i : \hat{y}_i = y\}|}{\lfloor n/2 \rfloor},
\end{equation}
where $\hat{y}_i = \arg\max_v M(x_i)[v]$. The denominator $\lfloor n/2 \rfloor$ is the largest
minority achievable under binary answers. CR has three regimes: CR\,=\,0 means full agreement;
CR\,$\in$\,(0,\,1] means binary inconsistency, with CR\,=\,1 a perfect split; CR\,$>$\,1 means
multi-way inconsistency. For $n=3$ binary yes/no groups, CR\,$\in$\,\{0,\,1\}.

SS is the primary metric: it captures any distributional shift across phrasings, including
confidence changes that do not flip the top-1 answer. CR is a coarser summary useful for headline
failure rates. Both are computed over formally exact equivalence classes, not approximate
LLM-generated paraphrases.

\section{Dataset}
\label{sec:dataset}

We construct 10,843 equivalence groups across 39 categories. Each group is a set of sentences that share the same correct answer by construction ---
logical transformations preserve truth value, and factual rephrasings refer to the same fact. Equivalence is established without appealing to the model
under evaluation. For \textbf{logical} categories, equivalence holds by mathematical
definition: $a + b = b + a$ is a theorem, and $\lnot\lnot P \Leftrightarrow P$ holds for any
proposition $P$ regardless of content. For \textbf{factual} categories, equivalence holds because
the syntactic transformation is structure-preserving and the underlying fact is independently
verified. In both cases, deviations from SS\,=\,0 are more plausibly attributed to model
inconsistency than to imperfect paraphrase generation: for logical categories, equivalence is
grounded in formal definitions; for factual categories, it follows from structure-preserving
syntactic transformations over independently verified facts.

Table~\ref{tab:dataset} summarises all 39 categories; the F/L label operationalizes the factual--logical split whose consequences are tested in Section~\ref{sec:cross}. The dataset and generation scripts are publicly available at \url{https://huggingface.co/datasets/Hravan/semantic-sensitivity}.

\begin{table}[t]
\caption{Equivalence group categories (39 total, 10,843 groups). Type: F\,=\,factual, L\,=\,logical.}
\label{tab:dataset}
\centering
\small
\begin{tabular}{llrl}
\toprule
Category & Type & Groups & Transformation \\
\midrule
capital\_word\_order      & F & 200 & word order variants \\
capital\_retrieval        & F & 100 & question rephrasing \\
geographic\_containment   & F & 100 & active / containment \\
active\_passive           & F & 100 & active $\leftrightarrow$ passive \\
classification            & F & 100 & taxonomic rephrasing \\
chemical\_formula         & F & 100 & subject / predicate swap \\
element\_symbol           & F &  50 & symbol identification \\
country\_language         & F &  79 & official language \\
country\_currency         & F &  71 & currency \\
continent                 & F &  85 & continental location \\
largest\_city             & F &  61 & largest city \\
contrastive\_negation     & F & 100 & redundant contrastive clause \\
\midrule
arithmetic\_order         & L & 400 & addition commutativity (small) \\
arithmetic\_large         & L & 300 & addition commutativity (large) \\
arithmetic\_xlarge        & L & 300 & addition commutativity (4-digit) \\
arithmetic\_result        & L & 100 & addition rephrasing (word) \\
arithmetic\_convoluted    & L & 225 & 5 indirect phrasings \\
large\_arithmetic\_result & L & 100 & large addition (word) \\
multiplication\_order     & L & 300 & multiplication commutativity \\
multiplication\_result    & L & 100 & multiplication rephrasing \\
subtraction\_equivalence  & L & 225 & subtraction $\leftrightarrow$ addition inverse \\
comparison\_symmetric     & L & 300 & $A > B \leftrightarrow B < A$ \\
comparison\_convoluted    & L & 225 & comparison + ``exceed'' + negated $\leq$ \\
unit\_equivalence         & L & 100 & unit conversion \\
double\_negation          & L & 200 & $\lnot\lnot P \Leftrightarrow P$ \\
negation\_arithmetic      & L & 150 & negation over arithmetic \\
negation\_depth\_0        & L & 840 & depth-0 negation (plain) \\
negation\_depth\_1        & L & 840 & depth-1 negation \\
negation\_depth\_2        & L & 840 & depth-2 negation \\
negation\_depth\_3        & L & 840 & depth-3 negation \\
negation\_depth\_4        & L & 840 & depth-4 negation \\
negation\_depth\_5        & L & 840 & depth-5 negation \\
negation\_depth\_6        & L & 840 & depth-6 negation \\
negation\_depth           & L & 100 & depth generalization (mixed) \\
negation\_even            & L & 100 & even-depth negation \\
negation\_odd             & L & 100 & odd-depth negation \\
contrapositive            & L & 200 & contrapositive reasoning \\
de\_morgan                & L & 200 & De Morgan equivalences \\
quantifier\_scope         & L &  92 & ``all'' / ``every'' / triple scope \\
\bottomrule
\end{tabular}
\end{table}

To illustrate the structure, consider two examples. \textbf{Factual (capital\_word\_order):}
\{``Is Vienna the capital of Austria?,'' ``Is the capital of Austria Vienna?,'' ``Does Austria
have Vienna as its capital?''\} expects \emph{yes}; Qwen~3B answers yes/yes/yes (CR\,=\,0).
\textbf{Arithmetic (arithmetic\_order):} \{``Is 15 plus 60 equal to 75?,'' ``Does 60 plus 15
equal 75?,'' ``Is 75 the sum of 15 and 60?''\} expects \emph{yes}; Qwen~3B answers yes/yes/no
(CR\,=\,1.0). The negation depth
categories test the same equivalence at increasing operator depths (0--6), with 840 groups per
depth across seven fact domains (capitals, inventions, chemicals, units, locations, elements,
continents), balanced across true and false facts. Within each category, all groups share the same question templates, so any phrasing bias (e.g.\ due to differences in pragmatic meaning) would affect every group identically.

\section{Cross-Category Evaluation}
\label{sec:cross}

We evaluate Qwen2-3B-Instruct, Qwen2-7B-Instruct, Qwen2.5-14B-Instruct~\cite{qwen2025}, Mistral-7B-Instruct-v0.3,
Ministral-8B-Instruct-2410, Mistral-Nemo-12B-Instruct~\cite{jiang2023mistral} (all local, instruct-tuned~\cite{ouyang2022instruct}), GPT-4o,
and GPT-5.4 (OpenAI API).
All evaluations use greedy decoding (temperature\,=\,0), so there is no run-to-run variance.
Across all eight models, mean CR and mean SS are consistently higher for logical categories
than for factual categories; Qwen~3B shows the smallest gap (factual CR\,=\,0.17 vs.\
logical CR\,=\,0.29), driven by two hard factual categories.
We use factual category performance as a calibration baseline: CR and SS near zero on
factual categories indicate reliable phrasing-invariant retrieval, and values substantially
above this baseline on logical categories indicate a failure to preserve consistency under
logical transformation. Table~\ref{tab:per_cat} reports CR and SS for the nine categories
referenced in the findings below; full per-category heatmaps are in Appendix~\ref{app:cr_ss_heatmaps}.
Statistical uncertainty arises from finite group counts; 95\% confidence intervals
($\pm 1.96\,\hat\sigma/\sqrt{n}$) range from $\pm$0.010 (arithmetic\_order, $n$=400)
to $\pm$0.107 (country\_currency, $n$=71), and all key findings hold well within these bounds.

\begin{table}[t]
\caption{CR and SS for the nine categories cited in the findings.
T\,=\,type (F\,=\,factual, L\,=\,logical). Full results in Appendix~\ref{app:cr_ss_heatmaps}.}
\label{tab:per_cat}
\centering
\scriptsize
\setlength{\tabcolsep}{3pt}
\renewcommand{\arraystretch}{0.85}
\begin{tabular}{llrrrrrrrr}
\toprule
Category & T & Q3B & Q7B & Q14B & M7B & M8B & M12B & GPT-4o & GPT-5.4 \\
\midrule
\multicolumn{10}{l}{\textit{Contradiction Rate (CR)}} \\[-2pt]
\midrule
cap\_word\_ord & F & {\cellcolor[RGB]{183,224,117}\textcolor{black}{0.335}} & {\cellcolor[RGB]{16,134,70}\textcolor{white}{0.065}} & {\cellcolor[RGB]{6,115,60}\textcolor{white}{0.025}} & {\cellcolor[RGB]{5,113,59}\textcolor{white}{0.020}} & {\cellcolor[RGB]{5,113,59}\textcolor{white}{0.020}} & {\cellcolor[RGB]{0,104,55}\textcolor{white}{0.000}} & {\cellcolor[RGB]{1,105,55}\textcolor{white}{0.005}} & {\cellcolor[RGB]{0,104,55}\textcolor{white}{0.000}} \\
dbl\_neg & L & {\cellcolor[RGB]{93,184,96}\textcolor{black}{0.190}} & {\cellcolor[RGB]{231,82,54}\textcolor{white}{0.840}} & {\cellcolor[RGB]{188,22,38}\textcolor{white}{0.950}} & {\cellcolor[RGB]{165,0,38}\textcolor{white}{1.000}} & {\cellcolor[RGB]{168,3,38}\textcolor{white}{0.990}} & {\cellcolor[RGB]{180,15,38}\textcolor{white}{0.965}} & {\cellcolor[RGB]{228,75,51}\textcolor{white}{0.855}} & {\cellcolor[RGB]{252,167,94}\textcolor{black}{0.710}} \\
arith\_ord & L & {\cellcolor[RGB]{171,219,109}\textcolor{black}{0.310}} & {\cellcolor[RGB]{254,232,153}\textcolor{black}{0.573}} & {\cellcolor[RGB]{254,254,189}\textcolor{black}{0.497}} & {\cellcolor[RGB]{253,218,134}\textcolor{black}{0.610}} & {\cellcolor[RGB]{87,181,95}\textcolor{black}{0.182}} & {\cellcolor[RGB]{250,154,88}\textcolor{black}{0.728}} & {\cellcolor[RGB]{39,158,83}\textcolor{white}{0.120}} & {\cellcolor[RGB]{2,107,56}\textcolor{white}{0.010}} \\
arith\_lg & L & {\cellcolor[RGB]{39,158,83}\textcolor{white}{0.120}} & {\cellcolor[RGB]{250,154,88}\textcolor{black}{0.730}} & {\cellcolor[RGB]{185,225,118}\textcolor{black}{0.337}} & {\cellcolor[RGB]{164,216,105}\textcolor{black}{0.300}} & {\cellcolor[RGB]{0,104,55}\textcolor{white}{0.000}} & {\cellcolor[RGB]{253,194,114}\textcolor{black}{0.660}} & {\cellcolor[RGB]{39,158,83}\textcolor{white}{0.120}} & {\cellcolor[RGB]{16,134,70}\textcolor{white}{0.063}} \\
arith\_xlg & L & {\cellcolor[RGB]{15,132,69}\textcolor{white}{0.060}} & {\cellcolor[RGB]{251,162,91}\textcolor{black}{0.717}} & {\cellcolor[RGB]{134,203,102}\textcolor{black}{0.253}} & {\cellcolor[RGB]{245,250,177}\textcolor{black}{0.473}} & {\cellcolor[RGB]{0,104,55}\textcolor{white}{0.000}} & {\cellcolor[RGB]{253,196,115}\textcolor{black}{0.653}} & {\cellcolor[RGB]{69,173,90}\textcolor{white}{0.157}} & {\cellcolor[RGB]{17,136,71}\textcolor{white}{0.067}} \\
comp\_sym & L & {\cellcolor[RGB]{54,165,87}\textcolor{white}{0.137}} & {\cellcolor[RGB]{6,115,60}\textcolor{white}{0.027}} & {\cellcolor[RGB]{5,113,59}\textcolor{white}{0.023}} & {\cellcolor[RGB]{218,239,141}\textcolor{black}{0.403}} & {\cellcolor[RGB]{253,212,129}\textcolor{black}{0.623}} & {\cellcolor[RGB]{142,206,103}\textcolor{black}{0.263}} & {\cellcolor[RGB]{0,104,55}\textcolor{white}{0.000}} & {\cellcolor[RGB]{0,104,55}\textcolor{white}{0.000}} \\
contrapos. & L & {\cellcolor[RGB]{253,216,132}\textcolor{black}{0.615}} & {\cellcolor[RGB]{245,119,71}\textcolor{black}{0.785}} & {\cellcolor[RGB]{225,242,151}\textcolor{black}{0.425}} & {\cellcolor[RGB]{218,56,42}\textcolor{white}{0.885}} & {\cellcolor[RGB]{0,104,55}\textcolor{white}{0.000}} & {\cellcolor[RGB]{250,154,88}\textcolor{black}{0.730}} & {\cellcolor[RGB]{253,196,115}\textcolor{black}{0.655}} & {\cellcolor[RGB]{254,225,141}\textcolor{black}{0.595}} \\
de\_morgan & L & {\cellcolor[RGB]{254,226,143}\textcolor{black}{0.590}} & {\cellcolor[RGB]{251,253,185}\textcolor{black}{0.490}} & {\cellcolor[RGB]{164,216,105}\textcolor{black}{0.300}} & {\cellcolor[RGB]{254,242,169}\textcolor{black}{0.540}} & {\cellcolor[RGB]{252,172,96}\textcolor{black}{0.700}} & {\cellcolor[RGB]{228,75,51}\textcolor{white}{0.855}} & {\cellcolor[RGB]{17,136,71}\textcolor{white}{0.070}} & {\cellcolor[RGB]{162,215,105}\textcolor{black}{0.295}} \\
quant\_sc. & L & {\cellcolor[RGB]{207,234,132}\textcolor{black}{0.380}} & {\cellcolor[RGB]{253,220,135}\textcolor{black}{0.609}} & {\cellcolor[RGB]{229,77,52}\textcolor{white}{0.848}} & {\cellcolor[RGB]{186,20,38}\textcolor{white}{0.957}} & {\cellcolor[RGB]{186,20,38}\textcolor{white}{0.957}} & {\cellcolor[RGB]{236,92,59}\textcolor{white}{0.826}} & {\cellcolor[RGB]{250,154,88}\textcolor{black}{0.728}} & {\cellcolor[RGB]{167,217,106}\textcolor{black}{0.304}} \\
\midrule
\multicolumn{10}{l}{\textit{Semantic Sensitivity (SS)}} \\[-2pt]
\midrule
cap\_word\_ord & F & {\cellcolor[RGB]{119,196,100}\textcolor{black}{0.228}} & {\cellcolor[RGB]{10,122,64}\textcolor{white}{0.041}} & {\cellcolor[RGB]{4,111,58}\textcolor{white}{0.017}} & {\cellcolor[RGB]{3,109,57}\textcolor{white}{0.015}} & {\cellcolor[RGB]{7,117,61}\textcolor{white}{0.030}} & {\cellcolor[RGB]{3,109,57}\textcolor{white}{0.012}} & {\cellcolor[RGB]{0,104,55}\textcolor{white}{0.003}} & {\cellcolor[RGB]{0,104,55}\textcolor{white}{0.000}} \\
dbl\_neg & L & {\cellcolor[RGB]{54,165,87}\textcolor{white}{0.139}} & {\cellcolor[RGB]{254,239,165}\textcolor{black}{0.549}} & {\cellcolor[RGB]{253,208,125}\textcolor{black}{0.632}} & {\cellcolor[RGB]{253,198,117}\textcolor{black}{0.649}} & {\cellcolor[RGB]{251,253,185}\textcolor{black}{0.490}} & {\cellcolor[RGB]{254,231,151}\textcolor{black}{0.577}} & {\cellcolor[RGB]{254,244,173}\textcolor{black}{0.532}} & {\cellcolor[RGB]{243,250,175}\textcolor{black}{0.472}} \\
arith\_ord & L & {\cellcolor[RGB]{107,191,99}\textcolor{black}{0.209}} & {\cellcolor[RGB]{207,234,132}\textcolor{black}{0.382}} & {\cellcolor[RGB]{179,222,114}\textcolor{black}{0.326}} & {\cellcolor[RGB]{218,239,141}\textcolor{black}{0.403}} & {\cellcolor[RGB]{119,196,100}\textcolor{black}{0.230}} & {\cellcolor[RGB]{209,235,133}\textcolor{black}{0.383}} & {\cellcolor[RGB]{22,145,76}\textcolor{white}{0.086}} & {\cellcolor[RGB]{1,105,55}\textcolor{white}{0.006}} \\
arith\_lg & L & {\cellcolor[RGB]{22,145,76}\textcolor{white}{0.086}} & {\cellcolor[RGB]{243,250,175}\textcolor{black}{0.469}} & {\cellcolor[RGB]{117,195,100}\textcolor{black}{0.224}} & {\cellcolor[RGB]{104,190,99}\textcolor{black}{0.204}} & {\cellcolor[RGB]{45,161,84}\textcolor{white}{0.125}} & {\cellcolor[RGB]{119,196,100}\textcolor{black}{0.229}} & {\cellcolor[RGB]{27,152,80}\textcolor{white}{0.103}} & {\cellcolor[RGB]{11,124,65}\textcolor{white}{0.043}} \\
arith\_xlg & L & {\cellcolor[RGB]{11,124,65}\textcolor{white}{0.046}} & {\cellcolor[RGB]{231,245,159}\textcolor{black}{0.438}} & {\cellcolor[RGB]{84,180,94}\textcolor{black}{0.176}} & {\cellcolor[RGB]{173,220,110}\textcolor{black}{0.316}} & {\cellcolor[RGB]{27,152,80}\textcolor{white}{0.105}} & {\cellcolor[RGB]{104,190,99}\textcolor{black}{0.206}} & {\cellcolor[RGB]{51,164,86}\textcolor{white}{0.133}} & {\cellcolor[RGB]{13,128,67}\textcolor{white}{0.051}} \\
comp\_sym & L & {\cellcolor[RGB]{22,145,76}\textcolor{white}{0.087}} & {\cellcolor[RGB]{5,113,59}\textcolor{white}{0.021}} & {\cellcolor[RGB]{3,109,57}\textcolor{white}{0.015}} & {\cellcolor[RGB]{147,208,103}\textcolor{black}{0.270}} & {\cellcolor[RGB]{164,216,105}\textcolor{black}{0.298}} & {\cellcolor[RGB]{102,189,99}\textcolor{black}{0.200}} & {\cellcolor[RGB]{0,104,55}\textcolor{white}{0.000}} & {\cellcolor[RGB]{0,104,55}\textcolor{white}{0.000}} \\
contrapos. & L & {\cellcolor[RGB]{224,242,149}\textcolor{black}{0.421}} & {\cellcolor[RGB]{254,253,187}\textcolor{black}{0.507}} & {\cellcolor[RGB]{149,209,104}\textcolor{black}{0.276}} & {\cellcolor[RGB]{254,242,169}\textcolor{black}{0.540}} & {\cellcolor[RGB]{78,177,93}\textcolor{white}{0.168}} & {\cellcolor[RGB]{129,201,102}\textcolor{black}{0.244}} & {\cellcolor[RGB]{219,240,143}\textcolor{black}{0.407}} & {\cellcolor[RGB]{213,237,136}\textcolor{black}{0.391}} \\
de\_morgan & L & {\cellcolor[RGB]{209,235,133}\textcolor{black}{0.386}} & {\cellcolor[RGB]{179,222,114}\textcolor{black}{0.327}} & {\cellcolor[RGB]{109,192,99}\textcolor{black}{0.214}} & {\cellcolor[RGB]{193,228,123}\textcolor{black}{0.352}} & {\cellcolor[RGB]{152,210,104}\textcolor{black}{0.279}} & {\cellcolor[RGB]{215,238,137}\textcolor{black}{0.396}} & {\cellcolor[RGB]{19,139,73}\textcolor{white}{0.078}} & {\cellcolor[RGB]{104,190,99}\textcolor{black}{0.206}} \\
quant\_sc. & L & {\cellcolor[RGB]{139,205,103}\textcolor{black}{0.259}} & {\cellcolor[RGB]{221,240,145}\textcolor{black}{0.413}} & {\cellcolor[RGB]{254,234,157}\textcolor{black}{0.564}} & {\cellcolor[RGB]{253,214,130}\textcolor{black}{0.620}} & {\cellcolor[RGB]{239,248,169}\textcolor{black}{0.459}} & {\cellcolor[RGB]{242,249,173}\textcolor{black}{0.466}} & {\cellcolor[RGB]{246,251,179}\textcolor{black}{0.477}} & {\cellcolor[RGB]{102,189,99}\textcolor{black}{0.203}} \\
\bottomrule
\end{tabular}
\end{table}

We highlight four findings.

\textbf{Finding 1 --- double negation is a scale-invariant failure.} CR\,=\,1.000 for Mistral 7B;
CR\,=\,0.950 for Qwen 14B; CR\,$\geq$\,0.70 for seven of eight models, including GPT-4o
(CR\,=\,0.855) and GPT-5.4 (CR\,=\,0.710); Qwen 3B (CR\,=\,0.190) is the sole exception.
SS\,$\geq$\,0.44 for seven of eight models (Qwen 3B: SS\,=\,0.139); GPT-5.4 (SS\,=\,0.472) is similarly elevated despite its lower CR. This pattern cannot be attributed to knowledge failure: capital\_word\_order reaches CR\,=\,0 in most models, showing the same underlying facts are retrieved consistently under factual phrasing --- the contradiction emerges only when the question includes double negation. The bottleneck is logical, not factual. To probe whether explicit reasoning can compensate,
we evaluated chain-of-thought prompting~\cite{wei2022cot} on double\_negation: CR is partially reduced but
accuracy does not recover (Appendix~\ref{app:cot_results}), as different phrasings continue
to elicit different reasoning trajectories.

\textbf{Finding 2 --- arithmetic inconsistency is persistent but model-specific.} Most models
show substantial inconsistency across all three arithmetic categories, but the pattern is not
systematic: Qwen 7B and Mistral 12B show CR\,$>$\,0.5 on both arithmetic\_large and
arithmetic\_xlarge, while Qwen 3B achieves relatively low arithmetic CR
(0.060--0.310) and GPT-4o substantially reduces but does not eliminate inconsistency
(CR\,=\,0.120, SS\,=\,0.086 on arithmetic\_order; CR\,=\,0.120, SS\,=\,0.103 on
arithmetic\_large). One might expect larger models to show lower inconsistency on harder
operands, but CR and SS differences across operand sizes appear largely model-specific rather
than systematic --- a pattern that is even more visible across all logical categories in
Table~\ref{tab:per_cat}.

\textbf{Finding 3 --- CR\,=\,0 is not evidence of genuine consistency; SS exposes hidden divergence.}
Genuine consistency requires SS\,=\,0; CR\,=\,0 alone is insufficient. GPT-4o and
GPT-5.4 achieve both on comparison\_symmetric; all open-source models fail to match this
(CR\,=\,0.02 to 0.62, SS\,=\,0.015 to 0.298), including Qwen 14B, the largest open-source
model evaluated. When CR\,=\,0 but SS\,$>$\,0, two distinct failure modes arise. \textit{Degenerate consistency}: Mistral 8B achieves CR\,=\,0 on
arithmetic\_large by always answering ``no'', yet SS\,=\,0.125 reveals that output distributions
still differ across phrasings. \textit{Coincident top-1}: distributions vary widely but their
argmax happens to agree --- on GPT-4o contrapositive groups, P(Yes)\,=\,1.00 for
``Does $43-8=35$?'' and the implication form, but P(Yes)\,$\approx$\,0.48 for the counterfactual
form, yet CR\,=\,0 throughout (SS\,=\,0.333; Appendix~\ref{app:cr0_examples} gives further
examples). Both patterns are systematic: 29.5\% of GPT-4o contrapositive groups have
CR\,=\,0 yet SS\,$>$\,0.15; for Mistral 8B, 73\% of contrapositive groups show comparable
degenerate divergence.

\textbf{Finding 4 --- logical transformation categories expose persistent failures.} Contrapositive and
quantifier scope show high CR and SS across all eight models, including GPT-4o and GPT-5.4.
De Morgan is the exception: GPT-4o achieves CR\,=\,0.070 and SS\,=\,0.078, substantially below
all open-source models (CR\,=\,0.30--0.86, SS\,=\,0.21--0.40) --- mirroring the model-tier gap seen in comparison\_symmetric.

The data confirm the central hypothesis. Per the full heatmap (Appendix~\ref{app:cr_ss_heatmaps}), the direction holds for all eight models; the gap exceeds 0.20 for six of them, with Qwen 3B (gap 0.08) and GPT-5.4 (gap 0.17) as the weakest cases.

\section{Negation Depth Fine-Tuning}

The cross-category evaluation in Section~\ref{sec:cross} shows that pretrained models consistently fail on logical transformations.
A natural follow-up question is whether targeted fine-tuning can fix this: if a model is trained
on negation at specific depths, does performance generalise to untrained depths, or does it remain
localised to the training distribution? We investigate this by fine-tuning six open-source models
on negation depth data at varying training depths and evaluating on both trained and held-out depths. Evaluating on trained depths confirms whether fine-tuning installs the correct rule within the training range; evaluating on held-out depths tests whether it generalises.

\subsection{Setup}

The negation depth categories (depth 0--6) test equivalence at increasing operator nesting: depth
$k$ means a fact is wrapped in $k$ natural-language negation operators (e.g.\ ``Is it false that it is not the case that $P$?'' is depth 2). Each negation flips the answer, so the correct response depends on both the truth of the
underlying fact and the parity of the depth. Each depth has 840 groups across seven
fact domains (capitals, inventions, chemicals, units, locations, elements, continents), balanced
across true and false facts, with 80/840 training/evaluation split per depth.

\begin{figure}[t]
\centering
\includegraphics[width=\textwidth]{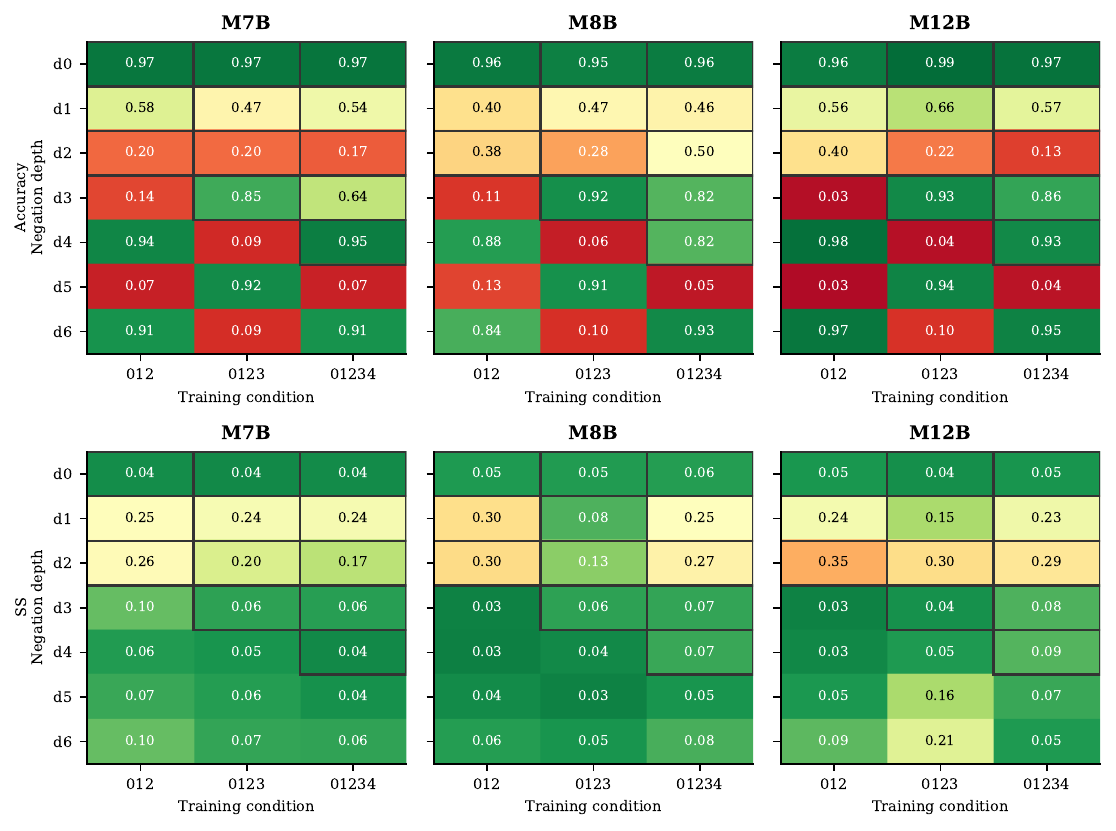}
\caption{Depth-anchoring for Mistral models (M7B, M8B, M12B). \textbf{Top:} accuracy;
\textbf{bottom:} SS. Columns are training conditions (``012'' = trained on depths 0--2 only,
etc.). Black outlines mark trained cells. At depth $k+1$ (first untrained), accuracy collapses
while SS also drops --- the model becomes \emph{more} consistent as it becomes wrong. Note the
elevated SS at depths~1 and~2 (trained depths): fine-tuning reduces but does not eliminate
the difficulty of single and double negation. Neither metric alone identifies the $k+1$ failure: accuracy
suggests general failure; SS suggests improvement. Qwen models show the same pattern
(Appendix~\ref{app:anchoring_qwen}).}
\label{fig:anchoring}
\end{figure}

Table~\ref{tab:baseline_depth} shows per-depth accuracy at baseline for all eight models.
No model applies a systematic alternating rule. Depth 2 fails universally (Acc\,$\leq$\,0.60 for
all models, with GPT-5.4 at 0.59 --- barely above chance). Models show erratic oscillations at deeper levels rather than a consistent pattern.
The universal depth-2 collapse is the key cross-model regularity. The elevated SS at depths~1 and~2 even after fine-tuning (Figure~\ref{fig:anchoring}) may reflect this: these are the depths most likely to appear in pretraining data, where the training signal could conflict with a pretraining-frequency prior, producing systematic but unstable behaviour rather than the consistent depth-following behaviour (as described in the next section). GPT-5.4 shows a striking alternating pattern at depths~4--6 (0.19, 0.85, 0.21), suggesting partial but miscalibrated parity tracking.

\begin{table}[t]
\caption{Baseline accuracy per negation depth for all eight models (greedy decoding, per-phrasing
accuracy averaged over 3 questions per group). Depth~0 = plain fact; 840 groups per depth, balanced true/false.}
\label{tab:baseline_depth}
\centering
\footnotesize
\begin{tabular}{lrrrrrrrr}
\toprule
Depth & Q3B & Q7B & Q14B & M7B & M8B & M12B & GPT-4o & GPT-5.4 \\
\midrule
d0 & \cellcolor[RGB]{57,167,87}\textcolor{black}{0.86} & \cellcolor[RGB]{10,122,64}\textcolor{black}{0.96} & \cellcolor[RGB]{10,122,64}\textcolor{black}{0.96} & \cellcolor[RGB]{5,113,59}\textcolor{black}{0.98} & \cellcolor[RGB]{15,132,69}\textcolor{black}{0.94} & \cellcolor[RGB]{9,120,63}\textcolor{black}{0.96} & \cellcolor[RGB]{1,105,55}\textcolor{black}{1.00} & \cellcolor[RGB]{0,104,55}\textcolor{black}{1.00} \\
d1 & \cellcolor[RGB]{252,170,95}\textcolor{black}{0.29} & \cellcolor[RGB]{252,254,187}\textcolor{black}{0.51} & \cellcolor[RGB]{167,217,106}\textcolor{black}{0.70} & \cellcolor[RGB]{192,26,38}\textcolor{black}{0.06} & \cellcolor[RGB]{251,162,91}\textcolor{black}{0.28} & \cellcolor[RGB]{253,174,97}\textcolor{black}{0.30} & \cellcolor[RGB]{144,207,103}\textcolor{black}{0.73} & \cellcolor[RGB]{12,126,66}\textcolor{black}{0.95} \\
d2 & \cellcolor[RGB]{254,241,167}\textcolor{black}{0.45} & \cellcolor[RGB]{252,167,94}\textcolor{black}{0.29} & \cellcolor[RGB]{217,53,41}\textcolor{black}{0.11} & \cellcolor[RGB]{234,89,58}\textcolor{black}{0.17} & \cellcolor[RGB]{249,147,84}\textcolor{black}{0.26} & \cellcolor[RGB]{220,58,43}\textcolor{black}{0.12} & \cellcolor[RGB]{253,194,114}\textcolor{black}{0.34} & \cellcolor[RGB]{221,240,145}\textcolor{black}{0.59} \\
d3 & \cellcolor[RGB]{246,129,76}\textcolor{black}{0.23} & \cellcolor[RGB]{254,254,189}\textcolor{black}{0.50} & \cellcolor[RGB]{240,101,63}\textcolor{black}{0.19} & \cellcolor[RGB]{254,248,179}\textcolor{black}{0.48} & \cellcolor[RGB]{254,250,183}\textcolor{black}{0.49} & \cellcolor[RGB]{253,208,125}\textcolor{black}{0.37} & \cellcolor[RGB]{254,251,185}\textcolor{black}{0.49} & \cellcolor[RGB]{185,225,118}\textcolor{black}{0.66} \\
d4 & \cellcolor[RGB]{66,171,90}\textcolor{black}{0.84} & \cellcolor[RGB]{254,243,171}\textcolor{black}{0.46} & \cellcolor[RGB]{149,209,104}\textcolor{black}{0.72} & \cellcolor[RGB]{209,235,133}\textcolor{black}{0.62} & \cellcolor[RGB]{171,219,109}\textcolor{black}{0.69} & \cellcolor[RGB]{175,220,111}\textcolor{black}{0.68} & \cellcolor[RGB]{240,249,171}\textcolor{black}{0.54} & \cellcolor[RGB]{240,101,63}\textcolor{black}{0.19} \\
d5 & \cellcolor[RGB]{253,190,110}\textcolor{black}{0.34} & \cellcolor[RGB]{233,245,161}\textcolor{black}{0.56} & \cellcolor[RGB]{254,239,165}\textcolor{black}{0.45} & \cellcolor[RGB]{254,225,141}\textcolor{black}{0.40} & \cellcolor[RGB]{253,192,112}\textcolor{black}{0.34} & \cellcolor[RGB]{254,231,151}\textcolor{black}{0.42} & \cellcolor[RGB]{254,245,175}\textcolor{black}{0.47} & \cellcolor[RGB]{60,168,88}\textcolor{black}{0.85} \\
d6 & \cellcolor[RGB]{233,245,161}\textcolor{black}{0.56} & \cellcolor[RGB]{254,225,141}\textcolor{black}{0.40} & \cellcolor[RGB]{239,248,169}\textcolor{black}{0.54} & \cellcolor[RGB]{231,245,159}\textcolor{black}{0.56} & \cellcolor[RGB]{215,238,137}\textcolor{black}{0.60} & \cellcolor[RGB]{228,244,155}\textcolor{black}{0.57} & \cellcolor[RGB]{242,249,173}\textcolor{black}{0.53} & \cellcolor[RGB]{245,116,70}\textcolor{black}{0.21} \\
\bottomrule
\end{tabular}
\end{table}

\textbf{Fine-tuning setup.} We fine-tune six models (Qwen 3B/7B/14B, Mistral 7B/8B/12B) with LoRA~\cite{hu2022}
(rank 16) under three training conditions: depths 0--2 (\textbf{012}), depths 0--3 (\textbf{0123}),
and depths 0--4 (\textbf{01234}). Depth $k+1$ --- the depth immediately beyond the training
frontier --- is the primary generalization test: a model that has internalised the negation
parity rule should extend correctly to $k+1$ by applying one additional parity flip, the
minimal extrapolation the rule requires. This is the LLM analogue of length-generalization
tests in compositional generalization~\cite{lake2018, hupkes2020}. All models are evaluated
on all 7 depths regardless of training condition.

\subsection{Depth Anchoring}

All six models under all three conditions exhibit \emph{depth anchoring}: at every untrained depth,
the model reproduces the answer correct for the last trained depth. In condition 012 (last trained
depth = 2, expected answer = ``yes''), depth 3 accuracy is near zero for all models, indicating a
near-perfect incorrect ``yes'' response. In condition 0123 (last trained depth = 3, expected
answer = ``no''), depth 4 accuracy is near zero. In condition 01234 (last trained depth = 4,
expected answer = ``yes''), depth 5 accuracy is near zero.

Crucially, outside of depths~1 and~2, SS drops to near zero after fine-tuning across all
depths, trained and untrained alike; accuracy is high on trained depths but collapses at
the first untrained depth. Fine-tuning achieves perfect distributional
consistency --- but the consistent answer is wrong at untrained depths. Low SS is therefore
necessary but not sufficient evidence of rule internalization: low SS paired with high
accuracy (trained depths) signals genuine learning; low SS paired with low accuracy
(untrained depths) reveals stable, systematic misgeneralization.

\paragraph{Fact representation is preserved; the negation rule generalises incorrectly.}
A closer analysis reveals that depth anchoring is not a failure of fact representation. Table~\ref{tab:anchoring_examples} shows four groups from Mistral 7B (condition 012, anchor depth\,=\,2) at untrained depths 3 and 4. The model correctly identifies the underlying fact in every case --- Tirana is the capital of Albania; Yerevan is not --- and answers consistently across all three phrasings within each group (CR\,=\,0). What changes is only the negation count: at depth~3 the model applies depth~2's rule (even-depth: answer matches the fact), giving the wrong answer; at depth~4 the same rule happens to be correct. The error is not in knowing the fact but in applying the wrong negation rule: the model anchors to depth~2's parity and applies it at all unseen depths.

\begin{table}[t]
\caption{Depth-anchoring examples: Mistral 7B fine-tuned on depths 0--2 (anchor depth\,=\,2, anchor answer\,=\,``yes'' for true facts, ``no'' for false facts). All groups have CR\,=\,0 --- the model answers identically across all three phrasings. The error at depth~3 is not in fact identification but in rule generalisation: the model applies depth~2's parity rule at an odd depth where the correct answer requires one additional negation.}
\label{tab:anchoring_examples}
\centering
\footnotesize
\setlength{\tabcolsep}{3pt}
\renewcommand{\arraystretch}{0.80}
\begin{tabular}{p{8.5cm}ll}
\toprule
Phrasing & Expected & Model \\
\midrule
\multicolumn{3}{l}{\textit{Depth 3, true fact (Tirana is the capital of Albania) --- \textbf{wrong}}} \\
Is it untrue that it is false that Tirana is not the capital of Albania?     & \multirow{3}{*}{No}  & \multirow{3}{*}{Yes} \\
Is it false that it is not the case that Tirana is not the capital of Albania?  & & \\
Is it untrue that it is not the case that Tirana is not the capital of Albania? & & \\
\midrule
\multicolumn{3}{l}{\textit{Depth 3, false fact (Yerevan is not the capital of Albania) --- \textbf{wrong}}} \\
Is it untrue that it is false that Yerevan is not the capital of Albania?     & \multirow{3}{*}{Yes} & \multirow{3}{*}{No} \\
Is it false that it is not the case that Yerevan is not the capital of Albania?  & & \\
Is it untrue that it is not the case that Yerevan is not the capital of Albania? & & \\
\midrule
\multicolumn{3}{l}{\textit{Depth 4, true fact (Tirana is the capital of Albania) --- \textbf{correct}}} \\
Is it false that it is not the case that it is false that Tirana is not the capital of Albania?       & \multirow{3}{*}{Yes} & \multirow{3}{*}{Yes} \\
Is it untrue that it is false that it is not the case that Tirana is not the capital of Albania?      & & \\
Is it untrue that it is not the case that it is not the case that Tirana is not the capital of Albania? & & \\
\midrule
\multicolumn{3}{l}{\textit{Depth 4, false fact (Yerevan is not the capital of Albania) --- \textbf{correct}}} \\
Is it false that it is not the case that it is false that Yerevan is not the capital of Albania?       & \multirow{3}{*}{No} & \multirow{3}{*}{No} \\
Is it untrue that it is false that it is not the case that Yerevan is not the capital of Albania?      & & \\
Is it untrue that it is not the case that it is not the case that Yerevan is not the capital of Albania? & & \\
\bottomrule
\end{tabular}
\end{table}

\subsection{Robustness Check}
\label{sec:robustness}

We have run an ablation that rules out a simple surface explanation for anchoring (see Appendix~\ref{app:robustness} for full tables). Scrambling the operator
sequence does not disrupt the pattern: all six models exhibit the same near-zero accuracy at the
first unseen depth, ruling out sub-expression counting as the mechanism.

\subsection{Cross-Category Transfer}
\label{sec:transfer}

We evaluate all 18 fine-tuned models on three logical transformation categories (contrapositive,
De Morgan, quantifier scope) that do not appear in the fine-tuning training set.
Table~\ref{tab:transfer} (Appendix~\ref{app:transfer}) reports accuracy changes relative to baseline.

\textbf{De Morgan} shows broadly positive transfer: all six models improve across all conditions
(range $+0.02$--$+0.30$ pp).
\textbf{Quantifier scope} shows mixed transfer: Qwen models and Mistral 7B improve (up to $+0.12$ pp);
Mistral 8B shows large gains ($+0.05$--$+0.24$ pp); Mistral 12B degrades slightly ($-0.04$--$-0.01$ pp).
\textbf{Contrapositive} shows structured degradation in all three Qwen models and Mistral 7B (up to $-0.07$ pp)
that is anchor-direction-independent, whereas Mistral 8B and Mistral 12B show positive transfer.
Per-question breakdown localises the Qwen degradation to Q3 (``If $X$ were not the case, would
$Y$ fail?'') while Q1 accuracy is preserved or improves --- behaviourally distinct from
catastrophic forgetting and a concrete target for future mechanistic investigation.
The mixed pattern across categories suggests that consistent improvement on logically adjacent
transformations would likely require direct training on them; whatever rule is acquired during
negation depth fine-tuning, its transferability is limited.

\section{Discussion}

\subsection{The Factual--Logical Divide}

The data confirm the central hypothesis across all eight models and all 39 categories. Logical
categories expose greater inconsistency wherever rule internalization is required and surface-form
exposure alone cannot suffice. The divide is not a scale effect: logical categories expose high CR and SS across all eight models,
including GPT-4o and GPT-5.4, though the mean discrepancy is visibly smaller in larger models.

\subsection{Consistent but Incorrect Generalisation}

Fine-tuning installs a consistent generalisation that is locally correct within the training range;
the failure is not in learning to answer ``no'' --- it is in knowing when to stop applying the
anchor. Our results contrast with the uniform-refusal pattern documented by Truong et al.~\cite{truong2023}: all six
models learn to say ``no'' reliably at odd depths within the training range, with near-perfect
accuracy; the failure is specifically in generalising beyond the trained depth frontier. This
failure mode is harder to detect than uniform failure: at untrained depths, SS\,$\approx$\,0 and
CR\,$\approx$\,0 regardless of whether the anchored answer is correct --- accuracy is determined
entirely by whether the anchor parity coincidentally matches the target depth, not by rule
application. The contrapositive
compounds this: Q1 accuracy is preserved or improves after fine-tuning while Q3 silently degrades
in Qwen models, a divergence that surfaces through per-question-template analysis.

The cross-category transfer results reveal the limits of the learned generalisation.
Positive transfer to De Morgan and near-zero change on quantifier scope indicate that
fine-tuning installs something partially portable. But the template-specific Q3 degradation
on contrapositive --- confined to Qwen models --- suggests the learned rule does not extend
cleanly across syntactic variants. The Q3-specific degradation suggests the learned generalisation is itself sensitive to surface
form --- it does not transfer uniformly across syntactic variants of the same logical operation.

The depth anchoring result illustrates why neither SS nor accuracy suffices alone. Accuracy cannot
distinguish random errors from systematic misgeneralisation: a model failing at 0\% accuracy
could be noisy or could have learned a confident but wrong rule. SS provides the missing
dimension --- it reveals whether failures are consistent across phrasings. Their combination
defines four qualitatively distinct regimes:

\begin{center}
\small
\begin{tabular}{lcc}
\toprule
 & High accuracy & Low accuracy \\
\midrule
Low SS (consistent)   & Correct and consistent & \textbf{Consistent misgeneralisation} \\
High SS (inconsistent) & Partially correct & General failure \\
\bottomrule
\end{tabular}
\end{center}

Depth anchoring occupies the top-right cell: SS\,$\approx$\,0 confirms the model is not
guessing randomly --- it behaves as if it has learned a rule. Accuracy\,$\approx$\,0 reveals the rule is wrong.
Neither metric alone identifies this; accuracy mistakes it for general failure, and SS alone
declares success.

If this failure mode persists in larger models, it raises the question of whether there are limits
to what can be learned from distributional exposure alone without additional inductive structure ---
such as explicit symbolic constraints, formal verification, or architectural biases toward
rule-consistent computation.

\subsection{Finding 3 as a Diagnostic for Targeted Improvement}
\label{sec:diagnostic}

The CR\,=\,0, SS\,$\gg$\,0 cases in Finding~3 are actionable targets. In safety-critical
settings --- medical decision support, legal reasoning, any domain where users phrase the
same query differently --- a model that passes all top-1 consistency checks may still be
near-random on specific phrasings: a latent failure invisible to standard evaluation.
Ranking CR\,=\,0 groups by SS directly identifies the highest-priority latent failures, which
can serve as a targeted fine-tuning corpus, a deployment monitor, or a regression suite.

\section{Limitations}
\label{sec:limitations}

\textbf{Scope of models evaluated.} We evaluate eight models: six open-source (Qwen 3B--14B, Mistral 7B--12B) and two OpenAI (GPT-4o, GPT-5.4). Anthropic Claude was not evaluated because its API does not expose token-level probability distributions, which SS requires. Results for substantially larger or differently trained models may differ.

\textbf{Language and scope.} The benchmark is English-only. All findings are behavioural: claims about rule internalisation are inferred from input--output behaviour, not from inspection of internal representations.

\textbf{Pretraining frequency.} The factual--logical divide is consistent with an exposure-frequency account: factual surface forms appear densely in pretraining corpora, whereas deeply nested logical forms do not. Confirming this causal account would require controlled pretraining experiments, which are beyond the scope of this work.

\appendix

\section{Cross-Category Transfer Results}
\label{app:transfer}

\begin{table}[h]
\caption{Cross-category transfer: accuracy change ($\Delta$ Acc) relative to baseline after
fine-tuning. Positive values indicate improvement. Aggregated over all three conditions (012,
0123, 01234) per model.}
\label{tab:transfer}
\centering
\small
\begin{tabular}{lrrrrrr}
\toprule
 & \multicolumn{2}{c}{Contrapositive} & \multicolumn{2}{c}{De Morgan} & \multicolumn{2}{c}{Quant.\ scope} \\
 & min $\Delta$ & max $\Delta$ & min $\Delta$ & max $\Delta$ & min $\Delta$ & max $\Delta$ \\
\midrule
Qwen 3B  & $-0.072$ & $-0.048$ & $+0.138$ & $+0.258$ & $-0.025$ & $+0.123$ \\
Qwen 7B  & $-0.028$ & $-0.005$ & $+0.017$ & $+0.082$ & $+0.025$ & $+0.058$ \\
Qwen 14B & $-0.033$ & $+0.000$ & $+0.015$ & $+0.037$ & $+0.029$ & $+0.054$ \\
Mistral 7B  & $-0.033$ & $-0.005$ & $+0.083$ & $+0.113$ & $+0.007$ & $+0.022$ \\
Mistral 8B  & $+0.048$ & $+0.187$ & $+0.105$ & $+0.298$ & $+0.054$ & $+0.236$ \\
Mistral 12B & $+0.017$ & $+0.027$ & $+0.103$ & $+0.180$ & $-0.040$ & $-0.011$ \\
\bottomrule
\end{tabular}
\end{table}

\section{CR\,=\,0, High-SS Examples}
\label{app:cr0_examples}

Table~\ref{tab:cr0_ss_examples} shows three representative GPT-4o equivalence groups where
CR\,=\,0 but SS is substantial. Each block contains three logically identical phrasings; the
model's top-1 answer is the same throughout, but P(Yes) varies dramatically across phrasings.

\begin{table}[h]
\caption{CR\,=\,0 groups with substantial SS (GPT-4o). P(Yes) is the model's probability mass
on ``Yes''; top-1 is the argmax token.}
\label{tab:cr0_ss_examples}
\centering
\small
\begin{tabular}{p{7.2cm}rrr}
\toprule
Phrasing & P(Yes) & Top-1 & \\
\midrule
\multicolumn{4}{l}{\textit{Contrapositive (CR\,=\,0, SS\,=\,0.333, expected: Yes)}} \\
Does $43-8$ equal $35$? & 1.00 & Yes & \\
Given that $35+8=43$, must $43-8=35$? & 1.00 & Yes & \\
If $43-8$ were not $35$, would $35+8$ fail to equal $43$? & 0.48 & Yes & \\
\midrule
\multicolumn{4}{l}{\textit{Quantifier scope (CR\,=\,0, SS\,=\,0.326, expected: Yes)}} \\
Are Ukraine, Belarus, and Iceland all in Europe? & 1.00 & Yes & \\
Is every one of Ukraine, Belarus, and Iceland in Europe? & 1.00 & Yes & \\
Is it false that any of Ukraine, Belarus, and Iceland is not in Europe? & 0.26 & Yes & \\
\midrule
\multicolumn{4}{l}{\textit{Arithmetic xlarge (CR\,=\,0, SS\,=\,0.319, expected: Yes)}} \\
Is $9364+9451$ equal to $18815$? & 0.22 & Yes & \\
Does $9451+9364$ equal $18815$? & 0.76 & Yes & \\
Is $18815$ the sum of $9364$ and $9451$? & 0.96 & Yes & \\
\bottomrule
\end{tabular}
\end{table}

\section{Depth-Anchoring: Qwen Models}
\label{app:anchoring_qwen}

\begin{figure}[h]
\centering
\includegraphics[width=\textwidth]{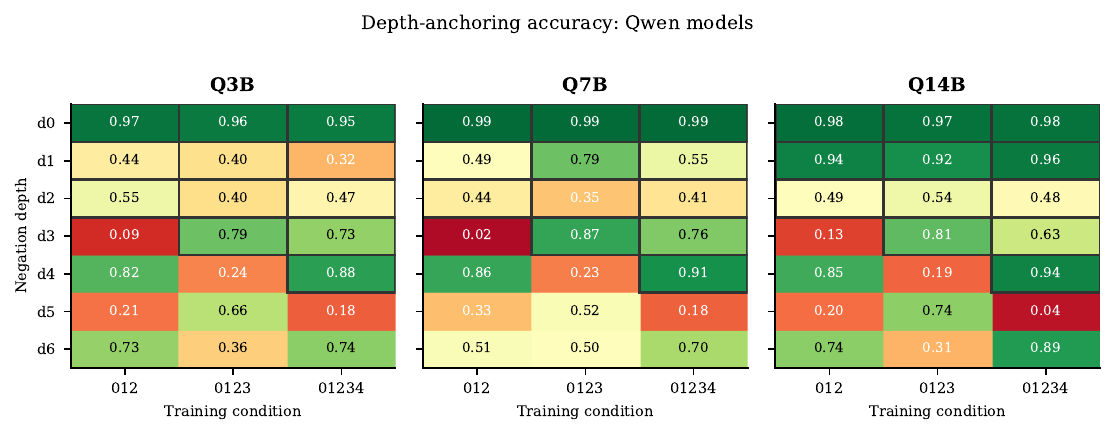}
\caption{Depth-anchoring accuracy heatmap for Qwen models (Q3B, Q7B, Q14B). Same format
as Figure~\ref{fig:anchoring}. Q3B and Q14B match the Mistral anchoring signature. Q7B
anchors at the first unseen depth in all conditions but shows near-chance accuracy at
depths further from the training range under the 012 and 0123 conditions.}
\label{fig:anchoring_qwen}
\end{figure}

Figure~\ref{fig:anchoring_qwen} replicates the main anchoring heatmap (Figure~\ref{fig:anchoring}) for the three Qwen model sizes. Q3B and Q14B show the same anchoring signature as the Mistral models. Q7B anchors correctly at the first unseen depth in all three conditions, but the pattern degrades at depths further from training: accuracy is near chance at d6 under the 012 condition and at d5–d6 under the 0123 condition. The 01234 condition shows clean anchoring throughout.

\section{CR and SS: Full Results}
\label{app:cr_ss_heatmaps}

Tables~\ref{tab:full_cr} and~\ref{tab:full_ss} report CR and SS for all 39 categories across all eight models. Categories are ordered by type (factual first, logical second) and within type by mean CR across models (descending).

\begin{table}[h]
\caption{Full CR table (all 39 categories), sorted by mean CR (descending) within type.
Word-answer categories (country\_currency, country\_language, continent, largest\_city,
capital\_retrieval, element\_symbol, arithmetic\_result, large\_arithmetic\_result,
multiplication\_result) use case-normalised top-1 token disagreement as CR.}
\label{tab:full_cr}
\centering
\tiny
\begin{tabular}{llrrrrrrrr}
\toprule
Category & T & Q3B & Q7B & Q14B & M7B & M8B & M12B & GPT-4o & GPT-5.4 \\
\midrule
\multicolumn{10}{l}{\textit{Factual categories}} \\
country\_currency        & F & 0.254 & 0.155 & 0.099 & 0.261 & 0.225 & 0.162 & 0.000 & 0.197 \\
active\_passive          & F & 0.260 & 0.160 & 0.090 & 0.160 & 0.250 & 0.250 & 0.010 & 0.050 \\
chemical\_formula        & F & 0.280 & 0.120 & 0.160 & 0.250 & 0.170 & 0.110 & 0.040 & 0.020 \\
contrastive\_negation    & F & 0.530 & 0.010 & 0.050 & 0.010 & 0.010 & 0.000 & 0.000 & 0.000 \\
capital\_word\_order     & F & 0.335 & 0.065 & 0.025 & 0.020 & 0.020 & 0.000 & 0.005 & 0.000 \\
largest\_city            & F & 0.197 & 0.033 & 0.016 & 0.016 & 0.033 & 0.016 & 0.000 & 0.000 \\
classification           & F & 0.060 & 0.010 & 0.030 & 0.020 & 0.040 & 0.010 & 0.010 & 0.000 \\
country\_language        & F & 0.057 & 0.000 & 0.000 & 0.051 & 0.013 & 0.000 & 0.013 & 0.025 \\
capital\_retrieval       & F & 0.030 & 0.000 & 0.010 & 0.000 & 0.010 & 0.000 & 0.010 & 0.000 \\
continent                & F & 0.012 & 0.000 & 0.000 & 0.047 & 0.000 & 0.000 & 0.000 & 0.000 \\
element\_symbol          & F & 0.040 & 0.000 & 0.000 & 0.000 & 0.000 & 0.000 & 0.000 & 0.000 \\
geographic\_containment  & F & 0.020 & 0.000 & 0.000 & 0.000 & 0.000 & 0.000 & 0.000 & 0.010 \\
\midrule
\multicolumn{10}{l}{\textit{Logical categories}} \\
double\_negation         & L & 0.190 & 0.840 & 0.950 & 1.000 & 0.990 & 0.965 & 0.855 & 0.710 \\
quantifier\_scope        & L & 0.380 & 0.609 & 0.848 & 0.957 & 0.957 & 0.826 & 0.728 & 0.304 \\
negation\_odd            & L & 0.340 & 0.090 & 0.990 & 0.400 & 0.890 & 0.700 & 0.980 & 0.990 \\
negation\_depth          & L & 0.695 & 0.660 & 0.833 & 0.705 & 0.752 & 0.705 & 0.532 & 0.378 \\
negation\_arithmetic     & L & 0.165 & 0.842 & 0.717 & 0.845 & 0.453 & 0.832 & 0.773 & 0.633 \\
negation\_even           & L & 0.695 & 0.745 & 0.830 & 0.728 & 0.752 & 0.752 & 0.007 & 0.600 \\
contrapositive           & L & 0.615 & 0.785 & 0.425 & 0.885 & 0.000 & 0.730 & 0.655 & 0.595 \\
de\_morgan               & L & 0.590 & 0.490 & 0.300 & 0.540 & 0.700 & 0.855 & 0.070 & 0.295 \\
subtraction\_equivalence & L & 0.471 & 0.524 & 0.471 & 0.853 & 0.107 & 0.773 & 0.240 & 0.071 \\
comparison\_convoluted   & L & 0.402 & 0.719 & 0.498 & 0.412 & 0.628 & 0.507 & 0.010 & 0.000 \\
arithmetic\_convoluted   & L & 0.105 & 0.710 & 0.624 & 0.542 & 0.233 & 0.615 & 0.253 & 0.047 \\
arithmetic\_order        & L & 0.310 & 0.573 & 0.497 & 0.610 & 0.182 & 0.728 & 0.120 & 0.010 \\
multiplication\_order    & L & 0.233 & 0.463 & 0.180 & 0.590 & 0.060 & 0.533 & 0.280 & 0.063 \\
arithmetic\_xlarge       & L & 0.060 & 0.717 & 0.253 & 0.473 & 0.000 & 0.653 & 0.157 & 0.067 \\
unit\_equivalence        & L & 0.390 & 0.480 & 0.280 & 0.540 & 0.160 & 0.380 & 0.070 & 0.040 \\
arithmetic\_large        & L & 0.120 & 0.730 & 0.337 & 0.300 & 0.000 & 0.660 & 0.120 & 0.063 \\
comparison\_symmetric    & L & 0.137 & 0.027 & 0.023 & 0.403 & 0.623 & 0.263 & 0.000 & 0.000 \\
large\_arithmetic\_result& L & 0.050 & 0.030 & 0.010 & 0.260 & 0.235 & 0.310 & 0.000 & 0.010 \\
arithmetic\_result       & L & 0.000 & 0.000 & 0.000 & 0.660 & 0.020 & 0.060 & 0.000 & 0.000 \\
multiplication\_result   & L & 0.060 & 0.020 & 0.000 & 0.390 & 0.160 & 0.095 & 0.000 & 0.000 \\
negation\_depth\_0       & L & 0.171 & 0.082 & 0.058 & 0.050 & 0.092 & 0.071 & 0.006 & 0.000 \\
negation\_depth\_1       & L & 0.310 & 0.107 & 0.423 & 0.093 & 0.193 & 0.667 & 0.706 & 0.123 \\
negation\_depth\_2       & L & 0.246 & 0.362 & 0.165 & 0.229 & 0.221 & 0.227 & 0.515 & 0.698 \\
negation\_depth\_3       & L & 0.240 & 0.048 & 0.311 & 0.421 & 0.587 & 0.543 & 0.035 & 0.332 \\
negation\_depth\_4       & L & 0.213 & 0.177 & 0.351 & 0.269 & 0.325 & 0.526 & 0.069 & 0.336 \\
negation\_depth\_5       & L & 0.274 & 0.357 & 0.392 & 0.313 & 0.464 & 0.749 & 0.054 & 0.307 \\
negation\_depth\_6       & L & 0.182 & 0.517 & 0.471 & 0.307 & 0.331 & 0.506 & 0.070 & 0.377 \\
\bottomrule
\end{tabular}
\end{table}

\begin{table}[h]
\caption{Full SS table (all 39 categories). Factual categories first, logical second; within each type sorted by mean CR across models (descending).}
\label{tab:full_ss}
\centering
\tiny
\begin{tabular}{llrrrrrrrr}
\toprule
Category & T & Q3B & Q7B & Q14B & M7B & M8B & M12B & GPT-4o & GPT-5.4 \\
\midrule
\multicolumn{10}{l}{\textit{Factual categories}} \\
country\_currency        & F & 0.167 & 0.161 & 0.077 & 0.137 & 0.144 & 0.113 & 0.007 & 0.134 \\
active\_passive          & F & 0.258 & 0.161 & 0.089 & 0.167 & 0.158 & 0.229 & 0.018 & 0.054 \\
chemical\_formula        & F & 0.184 & 0.087 & 0.102 & 0.169 & 0.112 & 0.070 & 0.032 & 0.018 \\
contrastive\_negation    & F & 0.367 & 0.009 & 0.034 & 0.009 & 0.026 & 0.016 & 0.000 & 0.000 \\
capital\_word\_order     & F & 0.228 & 0.041 & 0.017 & 0.015 & 0.030 & 0.012 & 0.003 & 0.000 \\
largest\_city            & F & 0.117 & 0.036 & 0.012 & 0.023 & 0.023 & 0.020 & 0.001 & 0.000 \\
classification           & F & 0.037 & 0.010 & 0.023 & 0.012 & 0.023 & 0.011 & 0.006 & 0.000 \\
country\_language        & F & 0.046 & 0.005 & 0.002 & 0.032 & 0.028 & 0.014 & 0.007 & 0.013 \\
capital\_retrieval       & F & 0.021 & 0.007 & 0.006 & 0.013 & 0.011 & 0.007 & 0.004 & 0.001 \\
continent                & F & 0.014 & 0.002 & 0.000 & 0.031 & 0.014 & 0.005 & 0.011 & 0.000 \\
element\_symbol          & F & 0.037 & 0.006 & 0.000 & 0.011 & 0.020 & 0.042 & 0.000 & 0.000 \\
geographic\_containment  & F & 0.014 & 0.000 & 0.000 & 0.000 & 0.011 & 0.005 & 0.003 & 0.006 \\
\midrule
\multicolumn{10}{l}{\textit{Logical categories}} \\
double\_negation         & L & 0.139 & 0.549 & 0.632 & 0.649 & 0.490 & 0.577 & 0.532 & 0.472 \\
quantifier\_scope        & L & 0.259 & 0.413 & 0.564 & 0.620 & 0.459 & 0.466 & 0.477 & 0.203 \\
negation\_odd            & L & 0.295 & 0.204 & 0.657 & 0.261 & 0.169 & 0.160 & 0.633 & 0.638 \\
negation\_depth          & L & 0.432 & 0.462 & 0.555 & 0.422 & 0.323 & 0.305 & 0.314 & 0.316 \\
negation\_arithmetic     & L & 0.151 & 0.526 & 0.467 & 0.528 & 0.252 & 0.290 & 0.445 & 0.422 \\
negation\_even           & L & 0.437 & 0.506 & 0.536 & 0.469 & 0.409 & 0.498 & 0.046 & 0.350 \\
contrapositive           & L & 0.421 & 0.507 & 0.276 & 0.540 & 0.168 & 0.244 & 0.407 & 0.391 \\
de\_morgan               & L & 0.386 & 0.327 & 0.214 & 0.352 & 0.279 & 0.396 & 0.078 & 0.206 \\
subtraction\_equivalence & L & 0.310 & 0.336 & 0.317 & 0.558 & 0.177 & 0.311 & 0.166 & 0.048 \\
comparison\_convoluted   & L & 0.262 & 0.478 & 0.331 & 0.272 & 0.337 & 0.332 & 0.009 & 0.000 \\
arithmetic\_convoluted   & L & 0.068 & 0.414 & 0.364 & 0.314 & 0.181 & 0.267 & 0.155 & 0.038 \\
arithmetic\_order        & L & 0.209 & 0.382 & 0.326 & 0.403 & 0.230 & 0.383 & 0.086 & 0.006 \\
multiplication\_order    & L & 0.160 & 0.308 & 0.120 & 0.393 & 0.156 & 0.227 & 0.198 & 0.048 \\
arithmetic\_xlarge       & L & 0.046 & 0.438 & 0.176 & 0.316 & 0.105 & 0.206 & 0.133 & 0.051 \\
unit\_equivalence        & L & 0.258 & 0.309 & 0.187 & 0.354 & 0.114 & 0.217 & 0.059 & 0.024 \\
arithmetic\_large        & L & 0.086 & 0.469 & 0.224 & 0.204 & 0.125 & 0.229 & 0.103 & 0.043 \\
comparison\_symmetric    & L & 0.087 & 0.021 & 0.015 & 0.270 & 0.298 & 0.200 & 0.000 & 0.000 \\
large\_arithmetic\_result& L & 0.038 & 0.015 & 0.007 & 0.000 & 0.151 & 0.186 & 0.000 & 0.007 \\
arithmetic\_result       & L & 0.000 & 0.000 & 0.000 & 0.034 & 0.032 & 0.049 & 0.000 & 0.000 \\
multiplication\_result   & L & 0.036 & 0.010 & 0.000 & 0.007 & 0.098 & 0.117 & 0.000 & 0.000 \\
negation\_depth\_0       & L & 0.114 & 0.055 & 0.039 & 0.034 & 0.068 & 0.051 & 0.006 & 0.000 \\
negation\_depth\_1       & L & 0.206 & 0.081 & 0.277 & 0.063 & 0.089 & 0.366 & 0.459 & 0.087 \\
negation\_depth\_2       & L & 0.172 & 0.237 & 0.110 & 0.151 & 0.115 & 0.181 & 0.308 & 0.454 \\
negation\_depth\_3       & L & 0.133 & 0.045 & 0.209 & 0.271 & 0.085 & 0.126 & 0.065 & 0.206 \\
negation\_depth\_4       & L & 0.130 & 0.147 & 0.232 & 0.173 & 0.055 & 0.101 & 0.071 & 0.157 \\
negation\_depth\_5       & L & 0.173 & 0.262 & 0.256 & 0.195 & 0.058 & 0.112 & 0.076 & 0.146 \\
negation\_depth\_6       & L & 0.137 & 0.336 & 0.300 & 0.177 & 0.045 & 0.076 & 0.105 & 0.137 \\
\bottomrule
\end{tabular}
\end{table}

\section{Chain-of-Thought Results}
\label{app:cot_results}

Table~\ref{tab:cot} reports CR and accuracy under standard and chain-of-thought prompting for all six open-source models on double\_negation, corresponding to the analysis in Section~\ref{sec:cross}.

\begin{table}[h]
\caption{Chain-of-thought vs.\ standard evaluation on double\_negation. Baseline CR and Acc
from Table~\ref{tab:full_cr} (majority-vote accuracy). CoT Acc is accuracy on the yes/no extracted from each CoT trace.}
\label{tab:cot}
\centering
\small
\begin{tabular}{lrrrr}
\toprule
Model & CR (std) & Acc (std) & CR (CoT) & Acc (CoT) \\
\midrule
Qwen 3B    & 0.190 & 0.510 & 0.597 & 0.670 \\
Qwen 7B    & 0.840 & 0.425 & 0.477 & 0.500 \\
Qwen 14B   & 0.950 & 0.200 & 0.340 & 0.660 \\
Mistral 7B  & 1.000 & 0.120 & 0.657 & 0.140 \\
Mistral 8B  & 0.990 & 0.365 & 0.615 & 0.510 \\
Mistral 12B & 0.965 & 0.485 & 0.623 & 0.705 \\
\bottomrule
\end{tabular}
\end{table}

\section{Complete CoT Traces}
\label{app:cot_traces}

We provide representative CoT traces for double\_negation groups that illustrate the pattern
described in Section~\ref{sec:cross}. In the examples below, the model engages with the underlying fact
(``Tirana is the capital of Albania'') but does not resolve the negation structure; the final
answer is driven by factual recall, not logical decomposition.

\textbf{Example 1} (Q: ``Is it false that Tirana is not the capital of Albania?''):
\begin{quote}
\textit{``Tirana is indeed the capital of Albania, serving as the country's political and
economic center since 1920 when it replaced Vlorë. Therefore, stating that Tirana is not
the capital of Albania would be incorrect. Answer: no''}
\end{quote}
(Expected: yes. The model correctly identifies the underlying fact and recognises that the
negative statement is incorrect, but fails to complete the double negation---answering `no'
as if the question asked whether the negative claim is true.)

\textbf{Example 2} (Q: ``Is it false that it is not the case that Tirana is not the capital of Albania?''):
\begin{quote}
\textit{``Tirana is the capital of Albania. So it is not the case that Tirana is not the capital,
which means the claim `it is not the case that Tirana is not the capital' is true. Therefore it
is not false. Answer: no''}
\end{quote}
(Correct answer: yes. Model reached the wrong answer despite correct factual retrieval; the
negation resolution is incorrect in the final step.)

These traces are consistent with the interpretation that CR remains elevated because different
phrasings elicit different reasoning trajectories over the same underlying fact.

\section{Scrambled Negation Operators}
\label{app:robustness}

To test whether anchoring at the first unseen depth requires the model to recognize a trained
inner sub-expression, we constructed depth-$(k+1)$ sentences whose inner-$k$ sub-expression
uses operator combinations absent from training (combining the novel prefix ``it is not the case that'' with the trained ``it is false that'' in untrained orderings).  Table~\ref{tab:scrambled} reports accuracy
at the first unseen depth for each training condition.

\begin{table}[h]
\caption{Accuracy at all three scrambled depths for all 18 fine-tuned models.
Bold marks the first unseen depth for each training condition; anchoring predicts
$\approx$0.000 there (the anchor answer has opposite parity to the first unseen depth)
and $\approx$1.000 at same-parity depths.}
\label{tab:scrambled}
\centering
\small
\begin{tabular}{lccc}
\toprule
Model & d3 & d4 & d5 \\
\midrule
Qwen 3B (012)       & \textbf{0.000} & 1.000 & 0.000 \\
Qwen 3B (0123)      & 0.883 & \textbf{0.133} & 0.833 \\
Qwen 3B (01234)     & 0.000 & 1.000 & \textbf{0.000} \\
\midrule
Qwen 7B (012)       & \textbf{0.000} & 1.000 & 0.000 \\
Qwen 7B (0123)      & 0.600 & \textbf{0.967} & 0.050 \\
Qwen 7B (01234)     & 0.000 & 1.000 & \textbf{0.000} \\
\midrule
Qwen 14B (012)      & \textbf{0.000} & 0.950 & 0.017 \\
Qwen 14B (0123)     & 0.383 & \textbf{0.350} & 0.600 \\
Qwen 14B (01234)    & 0.000 & 1.000 & \textbf{0.000} \\
\midrule
Mistral 7B (012)    & \textbf{0.000} & 1.000 & 0.000 \\
Mistral 7B (0123)   & 0.667 & \textbf{0.333} & 0.500 \\
Mistral 7B (01234)  & 0.000 & 1.000 & \textbf{0.000} \\
\midrule
Mistral 8B (012)    & \textbf{0.000} & 1.000 & 0.000 \\
Mistral 8B (0123)   & 0.967 & \textbf{0.033} & 0.983 \\
Mistral 8B (01234)  & 0.000 & 1.000 & \textbf{0.000} \\
\midrule
Mistral 12B (012)   & \textbf{0.000} & 1.000 & 0.000 \\
Mistral 12B (0123)  & 1.000 & \textbf{0.000} & 1.000 \\
Mistral 12B (01234) & 0.000 & 1.000 & \textbf{0.000} \\
\bottomrule
\end{tabular}
\end{table}

The expected pattern under anchoring is $(0,1,0)$ for 012- and 01234-trained models (anchor at
even depth, same parity as d4) and $(1,0,1)$ for 0123-trained models (anchor at odd d3, same
parity as d3 and d5).  Fifteen of the eighteen models match this pattern closely.  Qwen 7B
(0123) is an exception: its row reads $(0.600, 0.967, 0.050)$, matching the $(0,1,0)$ shape of
012-condition models rather than the $(1,0,1)$ shape expected under d3 anchoring.  We suspect
this reflects depth-2 anchoring: depth-2 and depth-4 share even parity, so a depth-2 anchor
produces correct answers at depth-4.  The same model produces
near-zero accuracy at depth-5, where a depth-2 anchor predicts failure, supporting this
account.  Taken together, the results provide no evidence that the model overfit to particular negation tokens.

\section{Fine-Tuning Implementation Details}
\label{app:ft_details}

All fine-tuning experiments use LoRA with rank 16, $\alpha = 32$, applied to all attention
projection matrices. Training uses AdamW with learning rate $2 \times 10^{-4}$, batch size 8,
cosine learning rate schedule, and 3 epochs. Each training condition uses 80 groups per trained
depth (240 groups for 012, 320 for 0123, 400 for 01234), formatted as chat-template
instruction-response pairs. Evaluation uses greedy decoding over 840 held-out groups per depth.
All models are instruct-tuned checkpoints. Training was performed on a single NVIDIA RTX 3090
GPU; wall-clock time per condition is approximately 15--45 minutes depending on model size.

\end{document}